\documentclass[11pt,letterpaper]{article}
\usepackage[T1]{fontenc}
\usepackage{lmodern}
\usepackage[margin=1in,top=0.93in,bottom=0.97in,footskip=30pt]{geometry}
\usepackage{amsmath,amssymb}
\usepackage{microtype}
\usepackage[round,authoryear]{natbib}
\usepackage{graphicx,booktabs,caption}
\usepackage{xcolor,listings}
\usepackage{tikz,circuitikz,pgfplots}
\usetikzlibrary{arrows.meta}
\pgfplotsset{compat=1.17}
\usepackage{titlesec}
\usepackage{needspace,etoolbox}
\apptocmd{\thebibliography}{\interlinepenalty=10000}{}{}
\usepackage{xurl}
\definecolor{linkblue}{HTML}{174C72}
\usepackage[colorlinks=true,linkcolor=linkblue,citecolor=linkblue,urlcolor=linkblue,
  pdfauthor={},pdftitle={Exploring Argumentative Knowledge in LLMs through Large-Scale Materialization}]{hyperref}
\titleformat{\section}{\large\bfseries}{\thesection.}{0.55em}{}
\titleformat{\subsection}{\normalsize\bfseries}{\thesubsection.}{0.55em}{}
\titlespacing*{\section}{0pt}{2.2ex plus .6ex minus .3ex}{1.1ex plus .2ex}
\titlespacing*{\subsection}{0pt}{2.1ex plus .5ex minus .3ex}{1ex}
\titlespacing*{\paragraph}{0pt}{1.7ex plus .4ex minus .3ex}{.55em}
\newcommand{\veg}{\textit{Vegetarianism}}
\newcommand{\raj}{\textit{Shakespeare}}
\newcommand{\art}{\textit{Art}}
\newcommand{\fla}{\textit{Flat}}
\newcommand{\bpre}{\ensuremath{b_{\mathrm{pre}}}}

\definecolor{papergray}{HTML}{F4F6F8}
\lstdefinestyle{promptstyle}{
  basicstyle=\ttfamily\fontsize{8.2}{9.1}\selectfont,
  breaklines=true,
  frame=single,
  rulecolor=\color{black!35},
  backgroundcolor=\color{papergray},
  columns=fullflexible,
  keepspaces=true,
  showstringspaces=false,
  aboveskip=0.6em,
  belowskip=0.6em
}
\lstdefinestyle{compactpromptstyle}{
  style=promptstyle,
  basicstyle=\ttfamily\scriptsize,
  aboveskip=0.5\baselineskip,
  belowskip=0.5\baselineskip,
  lineskip=-1pt,
  xleftmargin=0pt,
  xrightmargin=0pt,
  framexleftmargin=0pt,
  breakatwhitespace=true
}

\title{Exploring Argumentative Knowledge in LLMs\\
       through Large-Scale Materialization}
\author{%
  Martin Diller\textsuperscript{1}\thanks{%
    Corresponding authors -- Martin Diller
    (\texttt{martin.diller@hs-merseburg.de}) and
    Abdul Rehman Huzaifa
    (\texttt{abdul\_rehman.huzaifa@mailbox.tu-dresden.de}).},\enspace
  Sarah Alice Gaggl\textsuperscript{2},\enspace
  Yujia Hu\textsuperscript{2,3},\\
  Abdul Rehman Huzaifa\textsuperscript{2}\footnotemark[1],\enspace
  Simon Razniewski\textsuperscript{2,3},\enspace
  Doreen Straß\textsuperscript{1}\\[.5em]
  \small\textsuperscript{1}Hochschule Merseburg, Department of Engineering and Natural Sciences,\\
  \small Merseburg, Germany\\[.3em]
  \small\textsuperscript{2}TU Dresden, Faculty of Computer Science,\\
  \small Institute for Artificial Intelligence, Dresden, Germany\\[.3em]
  \small\textsuperscript{3}ScaDS.AI Center for Scalable Data Analytics and Artificial Intelligence,\\
  \small Dresden/Leipzig, Germany%
}
\date{}

\makeatletter
\renewcommand{\@maketitle}{%
  \begingroup\centering
  {\LARGE\bfseries\@title\par}%
  \ifx\@author\@empty\else
    \vskip 1em {\large\begin{tabular}[t]{@{}c@{}}\@author\end{tabular}\par}%
  \fi
  \endgroup
  \vspace{.3em}}
\makeatother

\begin{document}
\maketitle

\begin{abstract}
  Large language models (LLMs) owe much of their success to internalized knowledge whose nature and scope remain poorly understood. This holds in particular for substantive argumentative knowledge -- knowledge of arguments and counterarguments on controversial topics. Understanding the extent and quality of this knowledge is of particular interest as LLMs are increasingly used for argumentative tasks and for generating arguments in downstream applications, and as argumentation has also been proposed as a reasoning scaffold for improving the accuracy, transparency, and diversity of LLM outputs. Building on recent work on large-scale materialization of factual knowledge from LLMs, we present and evaluate a pipeline for recursively materializing argumentative knowledge in the form of abstract argumentation graphs, where nodes represent clusters of arguments judged to be rephrasings of one another and edges represent attacks. The materialization process is initiated by a controversial question. Through the recursive elicitation of counterarguments, we aim to explore the broader argumentative space induced by that question, including arguments concerning subsidiary issues. Applied to four questions using Llama-3.3-70B-Instruct, the pipeline yielded approximately 47{,}300 to 57{,}700 argument clusters and 100{,}000 to 108{,}900 directed attack relations per question. We investigate the growth, structure, and content of the resulting graphs. A preliminary human evaluation for one of the questions, concerning vegetarianism, suggests that the elicited arguments are generally well formed, while also highlighting challenges in identifying rephrasings and preserving attack relations during consolidation.
  \end{abstract}

\section{Introduction}
\label{sec:intro}
Large language models (LLMs) have substantially advanced natural language processing and artificial intelligence. Beyond their procedural capabilities, a key factor in their success is their internalized knowledge~\citep{Bubeck23}. Yet the nature and scope of this knowledge remain poorly understood and are usually studied through limited samples, such as ARC~\citep{ClarkArc18}, MMLU~\citep{HendrycksBBZMSS21}, or Humanity's Last Exam~\citep{Phan-last-exam25}. One important dimension is \emph{argumentative knowledge}. One aspect of this knowledge concerns common argument structures, which have been widely studied in argument mining, including work with LLMs~\citep{ChenCLB24,LiSSBN25,AijourQLW26}. Our focus here is on \emph{substantive} argumentative knowledge, namely knowledge of the arguments and counterarguments that can be advanced on controversial topics.

Understanding the extent and quality of argumentative knowledge in LLMs is increasingly important given their use for argumentative tasks, particularly in chatbots, and for generating arguments and counterarguments for downstream applications. Argumentation has also been proposed as a reasoning scaffold for improving the accuracy, transparency, and diversity of LLM outputs~\citep{IrvingCA18,KentonSKBABALTG24,DuLTTM24,Liang0JW00Y0T24,ChanCSYXZF024,MoniriHD25}, including in neurosymbolic systems that combine LLMs with formal models of argumentation~\citep{AtkinsonBGHPRST17}, such as argumentative large language models~\citep{FreedmanDG00T25} and ArgRAG systems~\citep{zhuphhdxzks25}. In many such systems, however, argumentative structures are either implicit or constructed only on a small scale for specific downstream tasks. This leaves open how much of the argumentative knowledge available to the model these systems draw on. Addressing this question calls for methods that provide broader access to the underlying argumentative knowledge, independently of the requirements of particular downstream tasks.

Building on recent work on the large-scale recursive materialization of factual knowledge from LLMs~\citep{HuNGR25,HuNGMR26}, we propose a pipeline for materializing argumentative knowledge through the recursive elicitation of counterarguments. Starting from a controversial question, the pipeline elicits arguments for and against a given position and subsequently prompts the LLM to generate counterarguments to previously elicited arguments. Of particular interest is the extent to which the arguments thus generated remain relevant to the initiating question as the recursion proceeds. The pipeline records the results as abstract argumentation graphs~\citep{Dung95,BaroniCG11}, where nodes represent clusters of arguments judged to be rephrasings of one another and directed edges represent attacks. Consolidating the graph during elicitation reduces redundancy and determines which arguments are explored further.

We examine the scale, growth and structure of the graphs obtained for four questions. Each graph contains more than 47{,}000 clusters, and all four contain both even and odd cycles. We investigate how the stance of the elicited arguments towards the initiating question varies with depth. For one of the questions, concerning vegetarianism, we also examine thematic diversity and conduct a preliminary human evaluation of argument well-formedness, attack correctness and the grouping of rephrasings. These results highlight the importance of the criteria used for deduplication, which determine the semantic granularity of the graph and may also affect the precision of the attack relation.

\paragraph{Further Related Work.}
Recursive elicitation of factual knowledge graphs was introduced by \citet{CohenGBG23}, scaled in GPTKB~\citep{HuNGR25,HuNGMR26}, studied for termination, reproducibility, and robustness~\citep{GR2026}, and adapted to encyclopedic knowledge~\citep{SaeedR26}. These methods address availability bias~\citep{TverskyKahneman73} in probing-based evaluations, but remain tied to specific knowledge types and representations. In particular, factual-triple and encyclopedic materialization do not target substantive argumentative knowledge.\footnote{For example, GPTKB contains only sparse metadata about a few arguments, such as links between the ``Zombie argument'', David Chalmers, physicalism, and consciousness.}

LLM-based argument generation is also well studied~\citep{LiSSBN25,AijourQLW26}. Much of this work focuses on individual arguments or task-specific settings~\citep{SahaSrihari23,LiuZZYZCZH23,VermaJC24,OzakiNNNY25}. Two particularly relevant approaches have emerged in parallel with our work. The syncIALO project~\citep{Betz25syncIALO} recursively generates argument maps by eliciting supporting and attacking arguments and checks for duplicates using semantic similarity. MArgE~\citep{NgEtAl25MArgE} uses semantic similarity to merge arguments across trees generated by multiple LLMs for claim verification.  Our focus is on exploring the argumentative space induced by a single question at large scale. Merging a counterargument into an existing cluster allows us to record an attack without initiating a new branch of exploration.

Clustering has also been studied in abstract argumentation. \citet{SaribaturWallner21} investigate how abstracting from an existing argumentation framework by clustering arguments affects the conclusions one can draw from it. In our setting, clusters are formed on the basis of natural language descriptions while the graph itself is being constructed.

Our work also relates to human-curated repositories such as the Argument Web, AIFdb, Debatepedia, and Kialo~\citep{ReedBDJKLPS17,LawrenceBRS12,CabrioVillata13,CabrioVillata14,MezzaG24,SahitajRSA0SM24,RoushSBZZBFMS24}.  While valuable, these resources depend on human contribution and curation; LLM-based materialization can broaden the scale, availability, and representational diversity of argumentative structures. \citet{KimEtAl26Collapse} investigate how much of the diversity of arguments in human debates is reflected in LLM-generated essays. We approach the question of diversity from a complementary perspective by examining the range of topics reached through successive rounds of counterargument generation.

\section{Recursive Materialization of Argumentative Knowledge from LLMs}
\paragraph{Methodology.}

Our approach starts with a typically controversial question. Inspired by the debating platform Kialo\footnote{\url{https://www.kialo.com}}, we use questions such as ``Should everyone be vegetarian?'' in our experiments. For simplicity, we focus on questions with ``Yes'' and ``No'' answers. Other questions require first identifying the possible positions, as in ``What is the best diet or dietary approach for health and well-being?'' We then adapt the recursive materialization of factual knowledge from LLMs~\citep{HuNGR25} to argumentation. Given initial Pro and Con arguments generated by an LLM, we prompt the LLM to generate counterarguments to each argument and continue recursively.

The main challenge in recursively materializing arguments from an LLM is that rephrasings, or slight variations, of the same arguments are repeatedly generated at massive scale. This creates redundancy and can yield inconsistent attack relations. For example, an attack may be recorded against one formulation of an argument but missed for a rephrasing of it. \citet{HuNGR25} consolidate their knowledge graph after materialization. Following \citet{SaeedR26}, we consolidate the argument graph during materialization.

\begin{figure}[t]
\centering
\resizebox{0.81\textwidth}{!}{%
    \begin{circuitikz}[
        every node/.style={font=\fontsize{9.1pt}{11.8pt}\selectfont}
      ]
\draw [ rounded corners = 15.0] (4.625,9.75) rectangle (7.125,8.75);
\node [font=\fontsize{10.8pt}{14.1pt}\selectfont, rotate around={-90:(0,0)}, inner xsep=0.080cm, inner ysep=0.085cm, rounded corners=0.020cm] at (14,12.25) {Argument Elicitation};
\draw [ color={rgb,255:red,0; green,0; blue,0}, draw opacity=0.04 , fill={rgb,255:red,70; green,190; blue,228}, fill opacity=1] (5.875,13.375) rectangle (6.25,11.375);
\draw [ color={rgb,255:red,0; green,0; blue,0}, draw opacity=0 , fill={rgb,255:red,70; green,190; blue,228}, fill opacity=1] (3.5,13.375) rectangle (3.875,11.375);
\draw [ color={rgb,255:red,0; green,0; blue,0}, draw opacity=0.02 , fill={rgb,255:red,70; green,190; blue,228}, fill opacity=1] (4.125,13.375) rectangle (4.5,11.375);
\draw [ color={rgb,255:red,0; green,0; blue,0}, draw opacity=0 , fill={rgb,255:red,70; green,190; blue,228}, fill opacity=1] (4.875,13.375) rectangle (5.25,11.375);
\draw [ color={rgb,255:red,255; green,255; blue,255}, draw opacity=1 , fill={rgb,255:red,231; green,215; blue,136}, fill opacity=0.81] (10.375,13.25) rectangle (13.125,12);
\node [font=\fontsize{10.8pt}{14.1pt}\selectfont, inner xsep=0.080cm, inner ysep=0.085cm, rounded corners=0.020cm] at (8.375,13.25) {LLM Counter};
\node [font=\fontsize{10.8pt}{14.1pt}\selectfont, inner xsep=0.080cm, inner ysep=0.085cm, rounded corners=0.020cm] at (8.25,12.875) {Argument Prompting};
\node [font=\fontsize{10.8pt}{14.1pt}\selectfont, inner xsep=0.080cm, inner ysep=0.085cm, rounded corners=0.020cm] at (11.625,12.875) {Candidate};
\node [font=\fontsize{10.8pt}{14.1pt}\selectfont, inner xsep=0.080cm, inner ysep=0.085cm, rounded corners=0.020cm] at (11.625,12.5) {Argument};
\node [font=\fontsize{10.8pt}{14.1pt}\selectfont, inner xsep=0.080cm, inner ysep=0.085cm, rounded corners=0.020cm] at (6,5.625) {Argument Clusters};
\draw [ rounded corners = 15.0] (4.625,8.5) rectangle (7.125,7.5);
\draw [ rounded corners = 15.0] (4.625,7.25) rectangle (7.125,6.25);
\draw [ fill={rgb,255:red,122; green,182; blue,116}, fill opacity=0.15, rounded corners = 21.6] (4.25,9.875) rectangle (7.625,5.125);
\draw [-{Stealth[scale=1.5]}, ] (-1.5,12) -- (-0.375,12)node[pos=0.5, fill={rgb,255:red,255; green,255; blue,255}, fill opacity=1, text opacity=1, inner xsep=0.080cm, inner ysep=0.085cm, rounded corners=0.020cm]{Yes};
\draw [-{Stealth[scale=1.5]}, ] (-1.5,12.75) -- (-0.375,12.75)node[pos=0.49, fill={rgb,255:red,255; green,255; blue,255}, fill opacity=1, text opacity=1, inner xsep=0.080cm, inner ysep=0.085cm, rounded corners=0.020cm]{No};
\draw [ color={rgb,255:red,0; green,0; blue,0}, draw opacity=0 , fill={rgb,255:red,147; green,197; blue,134}, fill opacity=0.22, rounded corners = 11.4] (-0.375,13.25) rectangle (1.875,11.375);
\node[anchor=center, align=center, inner xsep=0.080cm, inner ysep=0.085cm, rounded corners=0.020cm] at (0.75,12.3125) {\fontsize{10.8pt}{14.1pt}\selectfont LLM Seed \\ Argument \\ Prompting};
\node [font=\fontsize{10.8pt}{14.1pt}\selectfont, rotate around={90:(0,0)}, inner xsep=0.080cm, inner ysep=0.085cm, rounded corners=0.020cm] at (-1.75,12.5) {Question?};
\draw [-{Stealth[scale=1.5]}, ] (1.875,12.5) -- (3.5,12.5);
\draw [ color={rgb,255:red,0; green,0; blue,0}, draw opacity=0 , fill={rgb,255:red,235; green,189; blue,122}, fill opacity=1] (9.375,10.125) rectangle (13.5,9.25);
\node[anchor=center, align=center, inner xsep=0.080cm, inner ysep=0.085cm, rounded corners=0.020cm] at (11.4375,9.6875) {\fontsize{10.8pt}{14.1pt}\selectfont Candidate Embedding};
\draw [ color={rgb,255:red,0; green,0; blue,0}, draw opacity=0 , fill={rgb,255:red,235; green,189; blue,122}, fill opacity=1] (9.375,8.625) rectangle (13.5,7.875);
\node[anchor=center, align=center, inner xsep=0.080cm, inner ysep=0.085cm, rounded corners=0.020cm] at (11.4375,8.25) {\fontsize{10.8pt}{14.1pt}\selectfont Cluster Retrieval};
\draw [ color={rgb,255:red,0; green,0; blue,0}, draw opacity=0 , fill={rgb,255:red,235; green,189; blue,122}, fill opacity=1] (9.375,7.375) rectangle (13.5,6.625);
\node[anchor=center, align=center, inner xsep=0.080cm, inner ysep=0.085cm, rounded corners=0.020cm] at (11.4375,7) {\fontsize{10.8pt}{14.1pt}\selectfont Consistency Check};
\draw [ color={rgb,255:red,0; green,0; blue,0}, draw opacity=0 , fill={rgb,255:red,235; green,189; blue,122}, fill opacity=1] (9.375,6.125) rectangle (13.5,5.375);
\node[anchor=center, align=center, inner xsep=0.080cm, inner ysep=0.085cm, rounded corners=0.020cm] at (11.4375,5.75) {\fontsize{10.8pt}{14.1pt}\selectfont Similarity Check};
\draw [ color={rgb,255:red,0; green,0; blue,0}, draw opacity=0 , fill={rgb,255:red,235; green,189; blue,122}, fill opacity=1] (9.375,4.875) rectangle (13.5,4.125);
\node[anchor=center, align=center, inner xsep=0.080cm, inner ysep=0.085cm, rounded corners=0.020cm] at (11.4375,4.5) {\fontsize{10.8pt}{14.1pt}\selectfont LLM Rephrasing Check};
\draw [-{Stealth[scale=1.5]}, ] (11.75,12) -- (11.75,10.125);
\draw [-{Stealth[scale=1.5]}, ] (7.125,8) -- (9.375,8);
\draw  (1.375,4.25) -- (2.75,3.25) -- (4.125,4.25) -- (2.75,5.25) -- cycle;
\node [font=\fontsize{9.1pt}{11.8pt}\selectfont, fill={rgb,255:red,255; green,255; blue,255}, fill opacity=1, text opacity=1, inner xsep=0.080cm, inner ysep=0.085cm, rounded corners=0.020cm] at (2.75,4.25) {Merge accept?};
\draw [-{Stealth[scale=1.5]}, ] (9.375,4.25) -- (4.125,4.25);
\draw [ rounded corners = 6.6] (2.125,7.625) rectangle (3.25,6.875);
\node[anchor=center, align=center, fill={rgb,255:red,255; green,255; blue,255}, fill opacity=1, text opacity=1, inner xsep=0.080cm, inner ysep=0.085cm, rounded corners=0.020cm] at (2.6875,7.25) {\fontsize{9.1pt}{11.8pt}\selectfont merge};
\draw [-{Stealth[scale=1.5]}, ] (2.75,5.25) -- (2.75,6.875)node[pos=0.5, fill={rgb,255:red,255; green,255; blue,255}, fill opacity=1, text opacity=1, inner xsep=0.080cm, inner ysep=0.085cm, rounded corners=0.020cm]{Yes};
\draw [-{Stealth[scale=1.5]}, short] (0,4.25) .. controls (0,5.5) and (0,5.25) .. (0,6.75)node[pos=0.5, fill={rgb,255:red,255; green,255; blue,255}, fill opacity=1, text opacity=1, inner xsep=0.080cm, inner ysep=0.085cm, rounded corners=0.020cm]{No};
\draw [-{Stealth[scale=1.5]}, ] (0,8.75) .. controls (2.25,8.75) and (2.125,8.75) .. (4.25,8.75) node[pos=0.5, fill={rgb,255:red,255; green,255; blue,255}, fill opacity=1, text opacity=1, inner xsep=0.080cm, inner ysep=0.085cm, rounded corners=0.020cm]{Add};
\node [font=\fontsize{10.8pt}{14.1pt}\selectfont, rotate around={-90:(0,0)}, inner xsep=0.080cm, inner ysep=0.085cm, rounded corners=0.020cm] at (14,6.5) {Online Consolidation};
\draw [-{Stealth[scale=1.5]}, ] (1.875,12.125) -- (4.5,9.75)node[pos=0.5, fill={rgb,255:red,255; green,255; blue,255}, fill opacity=1, text opacity=1, inner xsep=0.080cm, inner ysep=0.085cm, rounded corners=0.020cm]{Add};
\draw [ color={rgb,255:red,0; green,0; blue,0}, draw opacity=0 , fill={rgb,255:red,70; green,190; blue,228}, fill opacity=1] (-0.25,8.75) rectangle (0.125,6.75);
\draw [-{Stealth[scale=1.5]}, ] (0,8.75) -- (3.5,12.25);
\node [font=\fontsize{9.1pt}{11.8pt}\selectfont, rotate around={45:(0,0)}, fill={rgb,255:red,255; green,255; blue,255}, fill opacity=1, text opacity=1, inner xsep=0.080cm, inner ysep=0.085cm, rounded corners=0.020cm] at (1.125,10.25) {Enqueue New Argument};
\draw [-{Stealth[scale=1.5]}, ] (3.25,7.25) -- (4.625,8);
\draw [short] (1.375,4.25) -- (0,4.25);
\node [font=\fontsize{9.1pt}{11.8pt}\selectfont, fill={rgb,255:red,255; green,255; blue,255}, fill opacity=1, text opacity=1, inner xsep=0.080cm, inner ysep=0.085cm, rounded corners=0.020cm] at (4.875,11.125) {Argument Queue};
\draw [ fill={rgb,255:red,231; green,194; blue,230}, fill opacity=0.16, rounded corners = 4.2, dashed] (-1,13.875) rectangle  (13.75,10.75);
\draw [ fill={rgb,255:red,0; green,0; blue,0}, fill opacity=0.06, rounded corners = 4.2, dashed] (-1,10.125) rectangle  (13.75,3);
\draw [short] (5.25,12.5) -- (5.875,12.5);
\draw [-{Stealth[scale=1.5]}, ] (6.25,12.5) -- (10.375,12.5);
\draw [-{Stealth[scale=1.5]}, ] (11.75,7.875) -- (11.75,7.375);
\draw [-{Stealth[scale=1.5]}, ] (11.75,6.625) -- (11.75,6.125);
\draw [-{Stealth[scale=1.5]}, ] (11.75,5.375) -- (11.75,4.875);
\draw [-{Stealth[scale=1.5]}, ] (11.75,9.25) -- (11.75,8.625);
\node [font=\fontsize{9.1pt}{11.8pt}\selectfont, rotate around={90:(0,0)}, inner xsep=0.080cm, inner ysep=0.085cm, rounded corners=0.020cm] at (-0.5,7.75) {New Argument};
\end{circuitikz}
}%
\caption{Recursive elicitation and online consolidation of arguments.}
\label{fig:pipeline}
\end{figure}
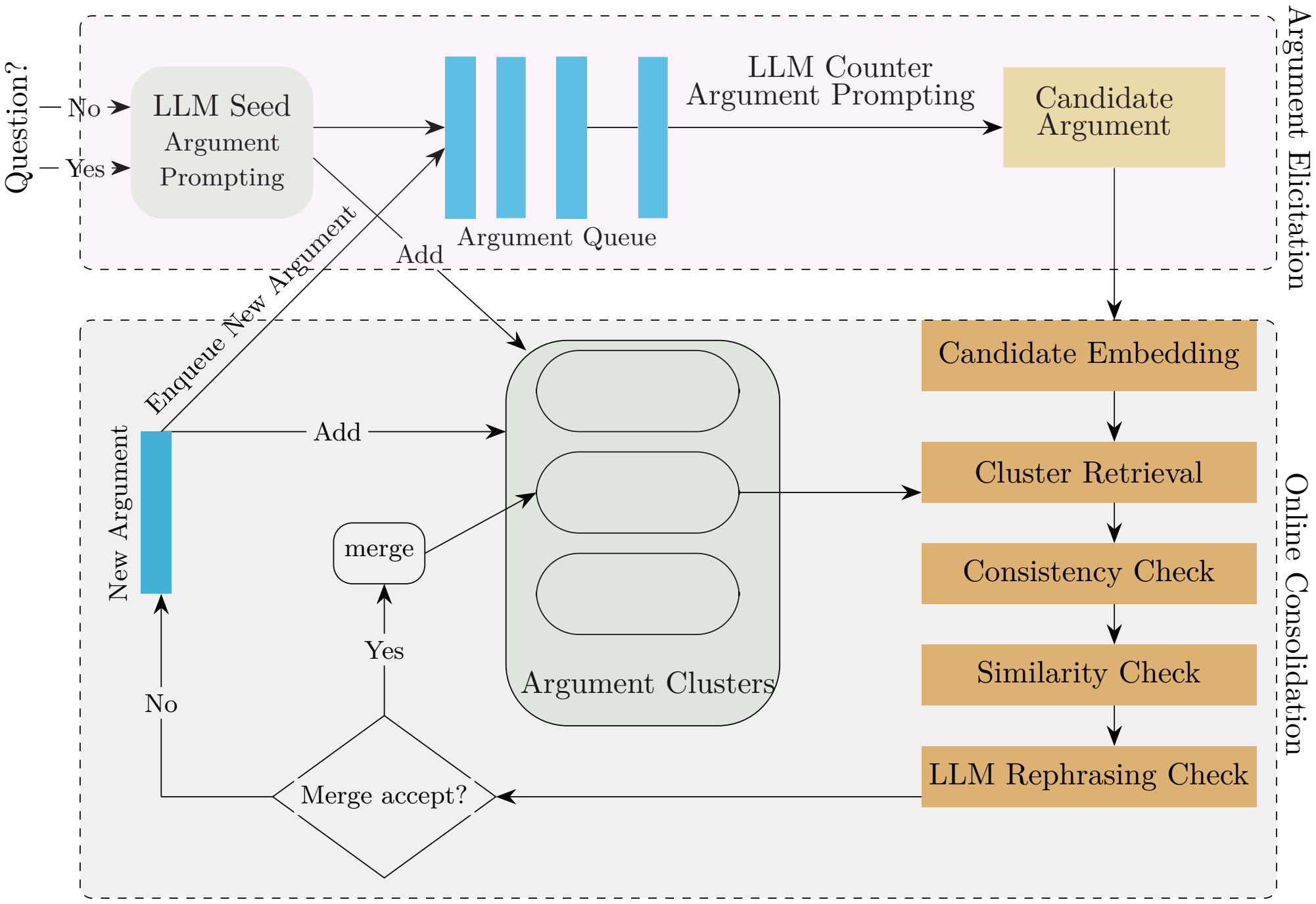

Specifically, we adopt a dynamic and constructive view of the nodes in the argument graph. Each node represents a cluster of arguments making the same point in slightly different forms. Deduplication thus checks, for each newly generated counterargument, whether there already exists a sufficiently similar cluster into which it can be merged. If so, the counterargument is merged into that cluster, which also inherits the attack relationship between the counterargument and the argument that prompted its generation. If no similar cluster is found, a new node, initiating a new argument cluster, is added to the graph, and counterarguments to this new argument are elicited from the LLM. Figure~\ref{fig:pipeline} illustrates the procedure.

\paragraph{Argument Prompting.} To initiate argument elicitation for an initial question, such as ``Should everyone be vegetarian?'', we identify Pro and Con positions, e.g., ``Everyone should be vegetarian'' and ``Not everyone should be vegetarian''. For these positions, we prompt the LLM to generate supporting arguments. The full prompts, including formatting instructions and additional meta-data generation, are provided in Appendix~\ref{apd:prompts}.

\Needspace{17\baselineskip}
Once initial arguments have been produced, we prompt the LLM to generate counterarguments to each of them. We repeat this step for every new counterargument that is not merged into an existing cluster during consolidation (see below). The expansion prompt supplies the argument to be challenged, without separately restating the initiating question or the sequence of preceding arguments. Its main instructions, which are similar to the prompt for the initial arguments, is reproduced below.

\begin{lstlisting}[style=compactpromptstyle]
    You are given the task of finding counter-arguments to a given argument on an issue.
    ...
    COUNTER-ARGUMENT RULES:
    - Each counter-argument must be relevant to the issue and must directly challenge the given argument.
    - Each counter-argument must be self-contained. In particular, it should be possible to understand the counter-argument without referring to the argument it is attacking.
    - The counter-arguments must be clearly distinct; they should not be rephrasings of the same point.
    - Counter-arguments may vary in length from one sentence to a short paragraph, but should not be more wordy than necessary.
    - If no convincing, uncontrived, relevant, and self-contained counter-arguments come to mind, output exactly: No good counter-arguments found.
    
    QUANTITY:
    - For less popular or less complex issues, the number of arguments may be small ranging from 5 to 20.
    - For popular or complex issues, the number of arguments may be larger ranging from 30 to 100 or more.
    
    ARGUMENT: {argument}
    \end{lstlisting}

\noindent Our aim is to capture arguments and counterarguments as they might arise in ordinary debate. We ask the LLM to challenge the given argument directly, but in this initial exploration of argument materialization deliberately leave it largely to the model to decide what counts as an argument and what constitutes an attack. We prescribe neither an internal structure for arguments nor a formal criterion for attack.  

The prompts allow the LLM to indicate that it can find no good arguments for a position or no good objections to an argument. We also encourage shorter, conversational arguments. Requiring arguments to be self-contained departs from everyday conversation -- where context is often implicit -- but fits the abstract argumentation graph model~\citep{BaroniCG11} and facilitates both deduplication and comprehension outside the original context. Finally, we observed little variation in the number of arguments elicited at each step without explicit instructions on quantity, consistent with the findings of \citet{HuNGR25}.

\begin{figure}[t]
    \centering
    \includegraphics[width=\textwidth]{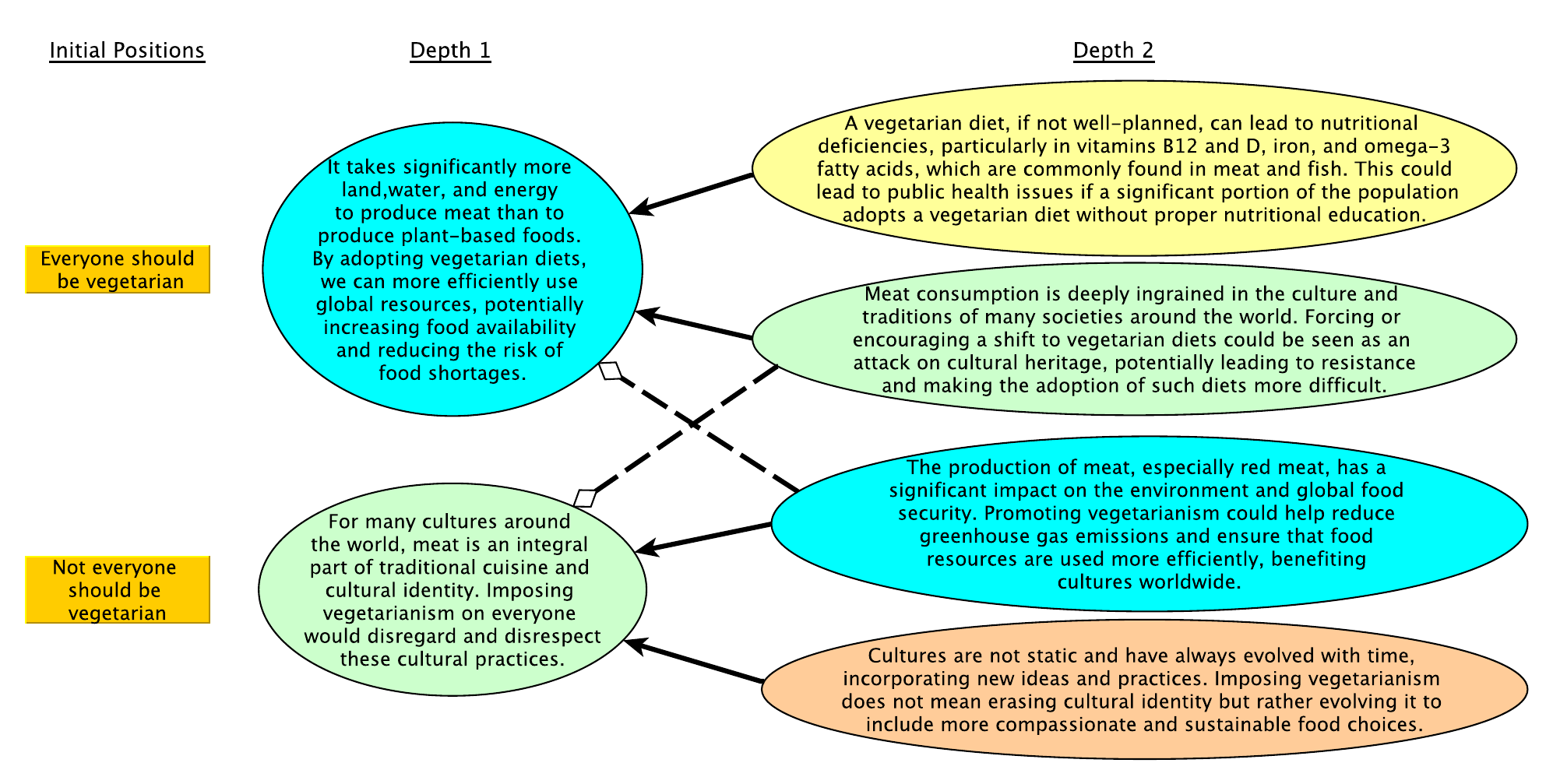}
    \caption{An excerpt from the \veg{} graph. The graph shows one initial argument for each position and two counterarguments to each. Rhombus-ended lines mark merges into clusters of similar arguments. The six arguments yield four clusters. Two contain the cultural arguments against vegetarianism and the environmental arguments in favor, respectively. The other two are singletons. The graph records reciprocal attacks between the two non-singleton clusters. Only depth-2 arguments that were not merged are later used to prompt the LLM for further counterarguments at depth 3.
    }
    \label{fig:vegetarianism-argument-map}
\end{figure}

\paragraph{Online Consolidation of the Argument Graph.} As noted above, arguments elicited during materialization are not treated directly as graph nodes. Instead, each initial argument starts a new argument cluster and serves as its ``representative argument''. During counterargument generation, each generated ``candidate'' counterargument is checked for possible merging into an existing cluster before a new node and cluster are created. Concretely, we maintain an embedding index for arguments. A cosine similarity above a fixed threshold between a candidate and existing cluster representatives triggers a sequence of merge checks.

The checks are as follows. First, the cluster must not contain the argument that prompted the candidate's generation (Consistency Check in Figure~\ref{fig:pipeline}). This rules out merging a counterargument into the cluster it attacks, which cosine similarity alone cannot guarantee. Second, under our strict merging policy, the candidate must be similar not only to the cluster representative but also to every other argument in the cluster (Similarity Check). Finally, if both checks succeed, we prompt the LLM to decide whether the candidate is a rephrasing of the cluster representative (LLM Rephrasing Check, Appendix~\ref{apd:prompts}). If all checks succeed, we merge the candidate into the cluster and record a directed edge from that cluster to the cluster of the argument that prompted the candidate. In line with our constructive view of the nodes of the argument graph, a candidate may be merged into more than one cluster. If the candidate is not merged into any cluster, it becomes the representative of a new cluster and we elicit counterarguments to it. In either case, an edge records that at least one member of the attacking cluster was elicited as an objection to the target representative.  The online consolidation process is illustrated in Figure~\ref{fig:vegetarianism-argument-map}.

\paragraph{Implementation.}\label{subsec:imp} We elicit (counter-)arguments using breadth-first search, parallelizing argument prompting but not online graph consolidation, to avoid errors in the merges. Arguments are embedded using Qwen3-Embedding-8B~\citep{qwen3embedding}. Exact similarity search is then performed by computing pairwise cosine similarities with vectorized NumPy operations~\citep{harris2020array}. We used a cosine similarity threshold of 0.8 to trigger the subsequent merge checks. The procedure can be applied with different generative models. In our experiments, we used Llama-3.3-70B-Instruct~\citep{meta_llama_3_3_70b_instruct_2024}. The pipeline is designed for HPC use and relies on Slurm for job scheduling. Our experiments used one H100 GPU, 14 CPU cores, and 120 GB of memory, with Qwen3-Embedding-8B run on CUDA using bfloat16. To avoid information loss, the pipeline periodically creates checkpoints by saving the current state and corpus, allowing execution to resume after interruptions.

\section{Experimental Analysis and Evaluation}
\label{sec:analysis}
\paragraph{Experimental Setup.}

Our evaluation focuses on the size and structure of the graphs, with a preliminary investigation of their content and quality. We selected four questions from debate templates suggested by the Kialo debate platform.\footnote{The templates at \url{kialo.edu} suggest questions for debate. Existing debates can be found at \url{kialo.com}.} The questions vary in subject matter, popularity and degree of controversy, ranging from factual questions to matters of interpretation and taste.

(a) \veg: Should everyone be vegetarian?
(b) \raj: Were Romeo and Juliet really in love?
(c) \art: Is representational art superior to abstract art?
(d) \fla: Is the Earth flat?

We ran the pipeline for one week on each question. We focus on \veg{} for the thematic analysis and human evaluation.  The materialized argument graphs and a simple explorer tool are publicly available on Figshare at \url{https://doi.org/10.6084/m9.figshare.32692386}.
 
\paragraph{Size and Structure of Argument Graphs.}

\begin{table}[t]
    \centering
    \scriptsize
    \caption{Size and structure of the materialized argument graphs.
    $D$ is the maximum depth reached by the breadth-first elicitation pipeline. Elicited arguments (Args), argument clusters ($|V|$), and directed attack relations
    ($|E|$) are reported in thousands. ``Red.'' is the relative decrease from elicited arguments to argument clusters. ``Late'' is the fraction of clusters whose
    representative argument was generated in one of the final two depths. The pre-frontier statistic $\bpre$ is the weighted average number of new clusters
    generated per expanded cluster over depths up to $D-2$, excluding the final two depths to reduce the effect of the stopping frontier. ``$V$ max size'' reports
    the largest observed cluster size. ``2-cycles'' counts unordered pairs of clusters that attack each other, and ``Odd cycle?'' records whether the argument graph
    contains an odd cycle.}
    \label{tab:size-structure}
    \setlength{\tabcolsep}{4pt}
    \begin{tabular}{@{}lccccccccccc@{}}
    \toprule
    Question
    & $D$
    & Args
    & $|V|$
    & Red.
    & $|E|$
    & $|E|/|V|$
    & Late
    & $\bpre$
    & $V$ max size
    & 2-cycles
    & Odd cycle? \\
    \midrule
    \veg
    & 7
    & 79.6
    & 54.9
    & 31.1\%
    & 108.9
    & 1.98
    & 87.2\%
    & 3.95
    & 78
    & 875
    & Yes \\
    \art
    & 7
    & 73.9
    & 47.3
    & 35.9\%
    & 107.5
    & 2.27
    & 88.6\%
    & 3.28
    & 65
    & 1{,}743
    & Yes \\
    \raj
    & 8
    & 83.2
    & 57.7
    & 30.6\%
    & 108.5
    & 1.88
    & 73.9\%
    & 3.43
    & 85
    & 1{,}472
    & Yes \\
    \fla
    & 8
    & 77.4
    & 55.6
    & 28.2\%
    & 100.0
    & 1.80
    & 76.2\%
    & 3.64
    & 163
    & 1{,}232
    & Yes \\
    \bottomrule
    \end{tabular}
\end{table}

Table~\ref{tab:size-structure} summarizes the size and structure of the materialized argument graphs. Under the same time budget, the four runs produced graphs of remarkably similar size, given the differences between the questions considered. This is particularly noteworthy for \fla, where the model generated ten initial arguments against the position that the Earth is flat and none in favor. Starting from these ten arguments, recursive elicitation of counterarguments nevertheless yielded a graph of approximately 55{,}600 argument clusters. Across the four questions, the number of clusters was 28--36\% lower than the number of elicited arguments, with the largest relative reduction for \art.

The large number of argument clusters obtained for each of the four questions even after consolidation suggests that the LLM used in our experiments is capable of generating a wide variety of arguments on quite different topics. Graphs of comparable size may, however, differ considerably in the range of issues addressed and the variety of lines of reasoning represented. We investigate the thematic diversity of the arguments in more detail for \veg{} below.

The global ratio $|E|/|V|$ depends on when the breadth-first elicitation process is stopped. Many of the clusters in the deepest layers were created near the end of the one-week runs and were never expanded. Consequently, no counterarguments were elicited for their representative arguments. Since these frontier clusters constitute a large fraction of all clusters, they tend to lower the observed edge-to-node ratio.

To make this frontier effect explicit, we report two depth-aware quantities. Let $D$ be the maximum depth reached in a run, and let $V_{\geq D-1}$ be the set of clusters whose representative argument was generated in one of the last two depths. The late-depth share is defined as $|V_{\geq D-1}|/|V|$ and ranges from 73.9\% to 88.6\% across the four questions. We also report the pre-frontier branching statistic
\[
  \bpre = \frac{\sum_{d=1}^{D-2} n_d b_d}{\sum_{d=1}^{D-2} n_d},
\]
where $n_d$ is the number of argument clusters initiated at depth $d$, and $b_d$ is the mean number of new clusters generated per representative at depth $d$. A counterargument counts as new if it initiates a cluster under our consolidation procedure. The extent to which this reflects argumentative novelty therefore depends on the accuracy with which the procedure identifies rephrasings. By excluding the last two depths, $\bpre$ focuses on the part of the graph least affected by the breadth-first stopping frontier. Across the four questions, $\bpre$ ranges from 3.28 to 3.95.

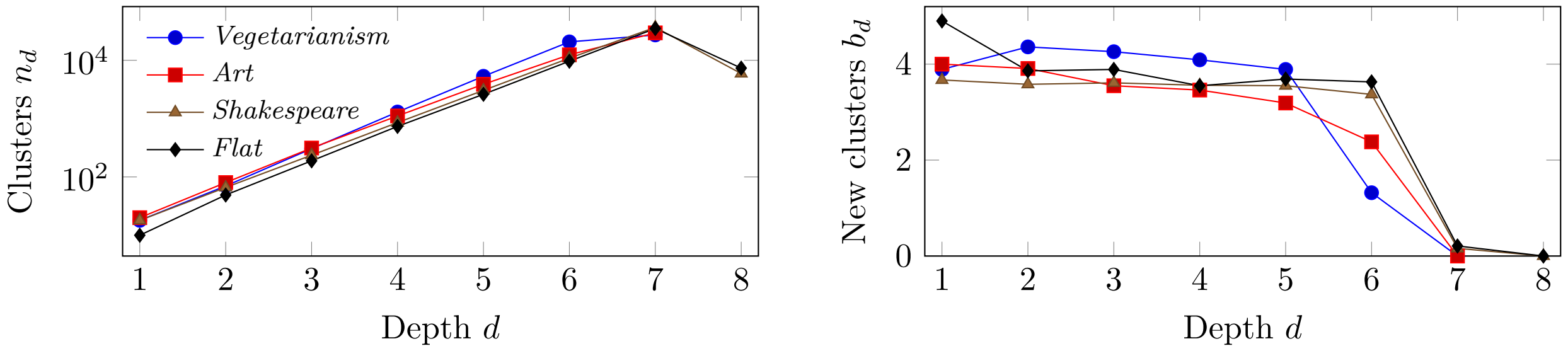
\begin{figure}[t]
    \centering

    \makebox[\textwidth][c]{%
    \begin{minipage}[t]{0.50\textwidth}
    \centering
    \begin{tikzpicture}
    \begin{axis}[
    width=\linewidth,
    height=4.2cm,
    xlabel={Depth $d$},
    ylabel={Clusters $n_d$},
    label style={font=\small},
    tick label style={font=\small},
    ymode=log,
    log basis y=10,
    xmin=0.8,
    xmax=8.2,
    xtick={1,2,3,4,5,6,7,8},
    legend style={
      font=\scriptsize,
      draw=none,
      fill=none,
      at={(0.02,0.98)},
      anchor=north west
    },
    legend cell align={left}
    ]
    \addplot+[mark=*] coordinates {
    (1,18) (2,70) (3,305) (4,1298) (5,5314) (6,20693) (7,27197)
    };
    \addplot+[mark=square*] coordinates {
    (1,20) (2,80) (3,313) (4,1110) (5,3878) (6,12413) (7,29528)
    };
    \addplot+[mark=triangle*] coordinates {
    (1,18) (2,66) (3,236) (4,854) (5,3049) (6,10865) (7,36689) (8,5926)
    };
    \addplot+[mark=diamond*] coordinates {
    (1,10) (2,49) (3,189) (4,735) (5,2612) (6,9639) (7,35053) (8,7343)
    };
    \legend{\veg,\art,\raj,\fla}
    \end{axis}
    \end{tikzpicture}

    \smallskip
    {\scriptsize (a) Argument clusters by depth.}
    \end{minipage}%
    \hspace{0.02\textwidth}%
    \begin{minipage}[t]{0.50\textwidth}
    \centering
    \begin{tikzpicture}
    \begin{axis}[
    width=\linewidth,
    height=4.2cm,
    xlabel={Depth $d$},
    ylabel={New clusters $b_d$},
    label style={font=\small},
    tick label style={font=\small},
    xmin=0.8,
    xmax=8.2,
    ymin=0,
    ymax=5.2,
    xtick={1,2,3,4,5,6,7,8}
    ]
    \addplot+[mark=*] coordinates {
    (1,3.89) (2,4.36) (3,4.26) (4,4.09) (5,3.89) (6,1.32) (7,0.00)
    };
    \addplot+[mark=square*] coordinates {
    (1,4.00) (2,3.91) (3,3.55) (4,3.46) (5,3.19) (6,2.38) (7,0.00)
    };
    \addplot+[mark=triangle*] coordinates {
    (1,3.67) (2,3.58) (3,3.61) (4,3.56) (5,3.55) (6,3.37) (7,0.16) (8,0.00)
    };
    \addplot+[mark=diamond*] coordinates {
    (1,4.90) (2,3.86) (3,3.89) (4,3.55) (5,3.69) (6,3.63) (7,0.21) (8,0.00)
    };
    \end{axis}
    \end{tikzpicture}

    \smallskip
    {\scriptsize (b) Mean number of new clusters per representative.}
    \end{minipage}%
    }

    \caption{Argument graph growth in relation to expansion depth. The number of argument clusters grows approximately exponentially until the stopping
    frontier, while $b_d$ remains relatively stable before the final two depths.}
    \label{fig:depth-profile}
\end{figure}

Figure~\ref{fig:depth-profile} shows the growth of the argument graphs in relation to depth. Up to depth~5, the number of argument clusters grows approximately exponentially for all four questions, with $b_d$ ranging from 3.19 to 4.90. In the two runs that reach depth~8 (\raj~and \fla), expansion remains high through depth~6. The sharp drop in $b_d$ at the final one or two depths reflects the stopping frontier and cannot by itself be taken as evidence of saturation.

The relative uniformity of $b_d$ across topics and depths before the stopping frontier is consistent with earlier observations concerning the regularity of the number of items elicited per prompt in knowledge materialization~\citep{HuNGR25,SaeedR26}. We also observed considerable uniformity in the length of the generated arguments, with average lengths across the four questions ranging from 256 to 266 characters (minimum 124, maximum 711).


Finally, thanks to the consolidation process, the materialized graphs are not merely breadth-first elicitation trees. All four graphs contain reciprocal attacks, thus also even cycles, but we have also verified for odd cycles.  This, as well as the massive number of arguments on a single topic\footnote{\citet{JundiEtAl23Node} report up to approximately 6{,}000 nodes per map in a collection of 1{,}378 Kialo argument maps. The comparison concerns scale only. Kialo maps and our graphs differ both in what constitutes a node and in how relations are recorded.}, is a distinction also to typical data-sets of arguments from debating platforms such as Kialo, which do not make explicit conflicts among arguments generated at different depths of a discussion.

\begin{figure}[t]
\centering
\includegraphics[width=1\textwidth]{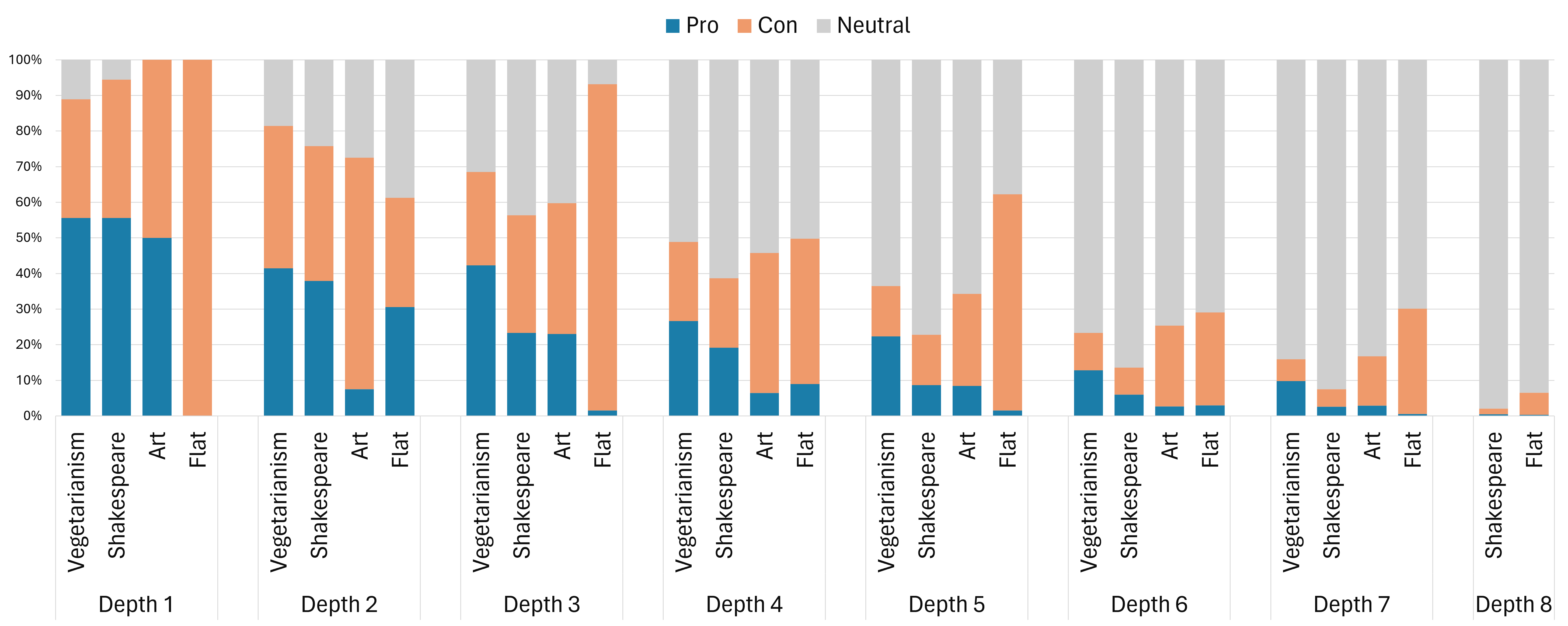}
    \caption{Stance of cluster representatives towards the initiating question, by generation depth.}
       \label{fig:stance-depth}
\end{figure}

\paragraph{Content.} We investigate two aspects of the content of the materialized argument graphs -- the distribution of arguments according to their stance towards the initiating question and the diversity of the topics they address. We investigate the former for all four questions and the latter for \veg, the question we examine in greater depth.

To determine the stance of the representative argument of each cluster, we used the LLM to classify it as Pro, Con or Neutral with respect to the initiating question (see Appendix~\ref{apd:prompts} for the prompt). Figure~\ref{fig:stance-depth} summarizes the results by generation depth.

For all four questions, we observe a general tendency for the proportion of arguments classified as Neutral to increase with depth. Considering all depths combined, the proportion of Neutral arguments ranges from 71\% for \fla{} to 90\% for \raj. Nevertheless, for all four questions, arguments classified as Pro or Con are still generated even at the final depth. For \raj{} and \fla, the proportions of Pro arguments at depth~8 are approximately 0.5\% and 0.4\%, respectively, and are barely visible in the figure.

The increasing proportion of Neutral arguments need not imply that the arguments become increasingly remote from the initiating question, as arguments concerning subsidiary issues may be highly relevant to it without directly supporting or opposing either initial position.

To investigate the thematic diversity of the arguments generated for \veg, we grouped the representative arguments of the materialized graph according to their subject matter. This clustering serves a different purpose from the clustering performed during online consolidation. Whereas the latter aims to identify rephrasings of the same argument, arguments addressing the same topic may make quite different or even opposing points.

We derived the topic clusters using all-mpnet-base-v2 sentence embeddings~\citep{reimers2019sentencebert,song2020mpnet}, UMAP~\citep{mcinnes2018umap}, HDBSCAN~\citep{mcinnes2017hdbscan}, and BERTopic~\citep{grootendorst2022bertopic}, together with an LLM prompt for topic labelling (see again Appendix~\ref{apd:prompts}). We obtained 110 topic clusters, with approximately 30\% of the representative arguments left unassigned.

\begin{figure}[t]
    \centering
    \includegraphics[width=0.95\linewidth]{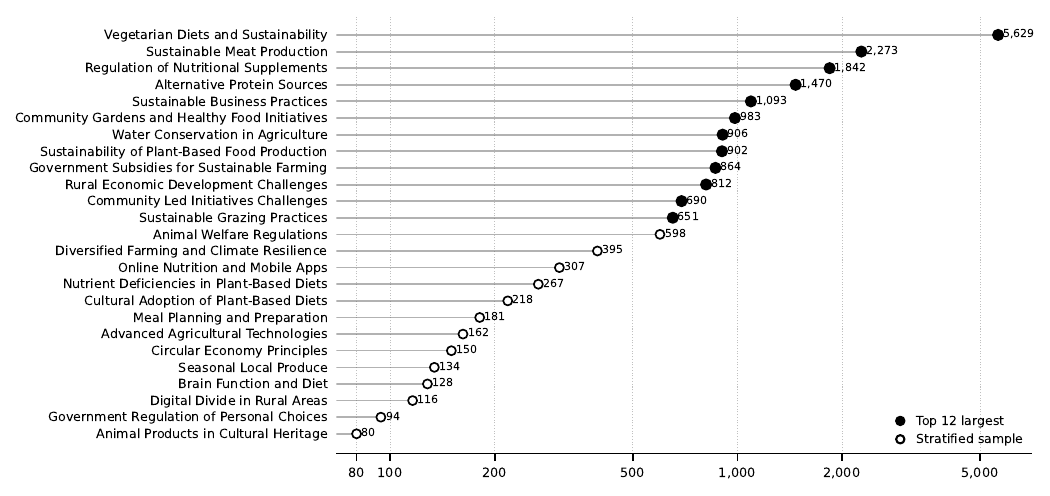}
    \vspace{-0.5em}
    \caption{Topic clusters of representative arguments for \veg. The figure shows the 12 largest clusters and a stratified sample of 13 others from the 110 clusters.}
    \label{fig:topic-clusters}
    \vspace{-0.5em}
\end{figure}

Figure~\ref{fig:topic-clusters} illustrates the considerable thematic diversity of the arguments generated for \veg, as well as the variation in the number of arguments associated with individual topics. The largest topic cluster alone contains more than 5{,}000 representative arguments. Most of the topics shown appear to be related, either directly or indirectly, to vegetarianism.  In this respect there seems to be a clear difference when materializing argumentative knowledge to materialization of factual or encyclopedic knowledge~\citep{HuNGR25,SaeedR26}, where materialization quickly moves into unrelated topics.    

\paragraph{Accuracy.} Two experts in argumentation conducted a small-scale human evaluation of the \veg{} graph along three dimensions -- (i) the quality of the generated arguments, (ii) the correctness of the attack relations and (iii) the quality of the online consolidation into argument clusters.

For argument quality, we sampled up to 30 arguments per depth, including all 18 initial arguments. Each argument was judged according to whether it would count as a well-formed argument in ordinary conversation, using the labels \emph{Yes}, \emph{Borderline}, and \emph{No}. We also recorded how familiar the type of argument was to the expert assessing it, using the labels \emph{Very familiar}, \emph{Somewhat familiar}, \emph{Not very familiar}, and \emph{Not familiar at all}.

For attack correctness, we selected 20 of the sampled arguments at each depth, again using all 18 arguments for depth~1. For each selected argument, we randomly sampled one incoming or outgoing attack by selecting an argument from a cluster that either attacks, or is attacked by, the cluster containing the selected argument. The experts then judged whether the argument from the attacking cluster challenged the argument from the target cluster, using the labels \emph{Yes}, \emph{Somewhat}, and \emph{No}.

Finally, as a proxy for cluster quality, we selected 10 of the sampled arguments at each depth and, for each of them, randomly selected another argument from the same cluster. The experts judged whether the two arguments were different phrasings of the same argument, using the labels \emph{Yes}, \emph{Almost}, and \emph{No}.

For each of the three dimensions, we report both a strict score, counting only \emph{Yes} judgements as correct, and a lenient score, also counting \emph{Borderline}, \emph{Somewhat}, and \emph{Almost} judgements, respectively, as acceptable. The results are summarized in Table~\ref{tab:accuracy-human}.

\begin{table}[t]
    \centering
    \caption{Human evaluation of argument, attack, and cluster quality for \veg.}
    \label{tab:accuracy-human}
    \small
    \renewcommand{\arraystretch}{0.85}
    \begin{tabular}{lrrrrr}
    \toprule
    Evaluation target & $n$ & Yes & Partial & No & Lenient \\
    \midrule
    Argument well-formedness & 198 & 94.4\% & 4.5\% & 1.0\% & 99.0\% \\
    Attack correctness & 138 & 59.4\% & 19.6\% & 21.0\% & 79.0\% \\
    Rephrasing correctness & 70 & 60.0\% & 32.9\% & 7.1\% & 92.9\% \\
    \bottomrule
    \end{tabular}
\end{table}

Argument well-formedness is high, with $94.4\%$ of the sampled arguments judged well formed under the strict criterion. Borderline and negative cases typically involve arguments that, despite the requirements in our prompts, are underspecified or not fully self-contained. A few negative instances may also be understood as cases of \emph{argumentative hallucination}, in which the generated text has only the surface form of an argument.

Among the $191$ arguments for which familiarity was rated, $36.1\%$ were judged \emph{Very familiar}, $34.0\%$ \emph{Somewhat familiar}, $27.2\%$ \emph{Not very familiar}, and $2.6\%$ \emph{Not familiar at all}. Contrary to our expectations, the breakdown of familiarity ratings by generation depth reveals no clear pattern (see Appendix~\ref{apd:familiarity} for details).

Attack correctness is considerably lower than argument well-formedness, with strict and lenient scores of $59.4\%$ and $79.0\%$, respectively. In $19.6\%$ of the cases, the attack relation was judged to hold to some extent. We see two possible sources of difficulty, which may also compound one another. First, some counterarguments generated by the LLM are only weakly connected to the argument that prompted their generation. In particular, a counterargument may provide reasons for adopting the opposite position without directly challenging the specific argument presented for the initial position.  Second, even when two arguments express essentially the same point, they may do so in ways that are directed at different targets. Since attack relations are inherited during consolidation, a clustering that is appropriate for one attack relation may be too coarse for another.

The cluster-quality results show a related pattern. Of the 70 pairs of arguments sampled within clusters, $60.0\%$ were judged to be rephrasings of the same argument and a further $32.9\%$ to be almost equivalent, yielding a lenient score of $92.9\%$. In particular, arguments within a cluster may share the same general point while differing slightly in emphasis, scope or supporting premises. As noted above, such differences may nevertheless be significant for the preservation of attack relations. These results highlight the importance of the criteria used for deduplication, which determine both the amount of redundancy retained in the graph and the semantic granularity of its argument clusters, and may thereby affect the precision of the attack relation.

\section{Conclusion and Future Work}

We have explored the substantive argumentative knowledge of an LLM through the recursive elicitation of arguments and counterarguments and their online consolidation into argumentation graphs. Despite the considerable differences between the four questions investigated, the resulting graphs exhibit remarkably similar patterns of growth, each comprising more than 47{,}000 argument clusters and approximately 100{,}000 directed attack relations. Online consolidation also gives rise to structural properties that go beyond those of the underlying elicitation trees, with all four graphs containing both even and odd cycles.

Our results suggest that a considerable variety of arguments can be elicited across quite different topics. The more detailed content analysis for \veg{} also revealed substantial thematic diversity, with 110 topic clusters identified. Interestingly, for each of the four questions, the majority of cluster representatives were classified as Neutral with respect to the initiating question, a tendency that generally becomes more pronounced with increasing generation depth.  On the other hand, our investigation of the thematic diversity of the \veg{} graph shows that, contrary to materialization of factual knowledge~\citep{HuNGR25,SaeedR26}, materialization of argumentative knowledge seems to remain substantially more on topic.  

Our preliminary human evaluation suggests that the elicited arguments are generally well formed, while also highlighting challenges in the identification of rephrasings and the preservation of attack relations during consolidation. In particular, differences between arguments that may appear relatively minor when assessing their semantic equivalence may nevertheless be significant when considering their attack relations. The trade-off between reducing redundancy and preserving such distinctions warrants further investigation.

Several limitations of our study should be acknowledged. Our experiments were conducted with a single generative model on four questions, and the extent to which the materialized graphs cover the argumentative knowledge available to the model remains an open question. The human evaluation was conducted by two argumentation experts on a relatively small sample from the \veg{} graph. Furthermore, our evaluation of consolidation considers the similarity of arguments within clusters, leaving open the extent to which rephrasings remain in different clusters. It also remains to be investigated how closely the judgements of the LLM concerning what constitutes an argument or an attack correspond to those of non-experts.

Building on work on factual and encyclopedic knowledge materialization~\citep{HuNGR25,SaeedR26,GR2026}, future work should investigate the reproducibility, robustness, termination and efficiency of argumentative knowledge materialization. Of particular interest is the extent to which independent runs and different LLMs recover the same arguments and attack relations. Comparing the materialized graphs with human-curated argument repositories could provide further insights into both the coverage and the quality of the elicited argumentative knowledge. Finally, evaluating attack relations before and after consolidation would help distinguish difficulties arising during argument generation from those introduced by consolidation itself.

\section*{Acknowledgements}

The authors gratefully acknowledge the computing time made available to them on the high-performance computer at the NHR Center of TU Dresden. This center is jointly supported by the Federal Ministry of Research, Technology and Space of Germany and the state governments participating in the NHR (\url{https://www.nhr-verein.de/unsere-partner}).

The authors used ChatGPT to improve the language and presentation of the paper, assist with coding, as well as check bibliographic details. The authors take full responsibility for the content of the paper.

\clearpage
\linespread{1}\selectfont
\begingroup
\fontsize{9.5}{11.3}\selectfont
\setlength{\bibsep}{.5\baselineskip plus 0.1\baselineskip}
\bibliographystyle{plainnat}
\bibliography{references_improved}

@article{Dung95,
  author        = {Phan Minh Dung},
  title         = {{On the Acceptability of Arguments and its Fundamental Role in Nonmonotonic
                    Reasoning, Logic Programming and n-Person Games}},
  journal       = {Artif. Intell.},
  volume        = {77},
  number        = {2},
  pages         = {321--357},
  year          = {1995},
  doi           = {10.1016/0004-3702(94)00041-X},
  url           = {https://doi.org/10.1016/0004-3702(94)00041-X}
}

@article{BaroniCG11,
  author        = {Pietro Baroni and Martin Caminada and Massimiliano Giacomin},
  title         = {{An introduction to argumentation semantics}},
  journal       = {Knowl. Eng. Rev.},
  volume        = {26},
  number        = {4},
  pages         = {365--410},
  year          = {2011},
  doi           = {10.1017/S0269888911000166},
  url           = {https://doi.org/10.1017/S0269888911000166}
}

@inproceedings{HuNGMR26,
  author        = {Yujia Hu and
                   Tuan{-}Phong Nguyen and
                   Shrestha Ghosh and
                   Moritz M{\"{u}}ller and
                   Simon Razniewski},
  editor        = {Sven Koenig and Chad Jenkins and Matthew E. Taylor},
  title         = {{{GPTKB} v1.5: {A} Massive Knowledge Base for Exploring Factual {LLM} Knowledge}},
  booktitle     = {Proc. of {AAAI} 2026},
  pages         = {41604--41606},
  year          = {2026},
  publisher     = {{AAAI} Press},
  doi           = {10.1609/aaai.v40i48.42354},
  url           = {https://doi.org/10.1609/aaai.v40i48.42354}
}

@inproceedings{HuNGR25,
  author        = {Yujia Hu and Tuan{-}Phong Nguyen and Shrestha Ghosh and Simon Razniewski},
  title         = {{Enabling {LLM} Knowledge Analysis via Extensive Materialization}},
  booktitle     = {Proceedings of the 63rd Annual Meeting of the Association for Computational
                   Linguistics (Volume 1: Long Papers)},
  pages         = {16189--16202},
  year          = {2025},
  publisher     = {Association for Computational Linguistics},
  doi           = {10.18653/v1/2025.acl-long.789},
  url           = {https://aclanthology.org/2025.acl-long.789/}
}

@inproceedings{SaeedR26,
  author        = {Muhammed Saeed and Simon Razniewski},
  title         = {{LLMpedia: {A} Transparent Framework to Materialize an LLM's Encyclopedic
                    Knowledge at Scale}},
  booktitle     = {Proceedings of the 2026 Conference on Empirical Methods in Natural Language
                   Processing},
  pages         = {56051--56087},
  year          = {2026},
  publisher     = {Association for Computational Linguistics},
  doi           = {10.18653/2026.emnlp-main.2469},
  url           = {https://aclanthology.org/2026.emnlp-main.2469/},
  eprint        = {2603.24080},
  archiveprefix = {arXiv}
}

@article{qwen3embedding,
  author        = {Zhang, Yanzhao and
                   Li, Mingxin and
                   Long, Dingkun and
                   Zhang, Xin and
                   Lin, Huan and
                   Yang, Baosong and
                   Xie, Pengjun and
                   Yang, An and
                   Liu, Dayiheng and
                   Lin, Junyang and
                   Huang, Fei and
                   Zhou, Jingren},
  title         = {{Qwen3 Embedding: Advancing Text Embedding and Reranking Through Foundation
                    Models}},
  journal       = {arXiv preprint arXiv:2506.05176},
  year          = {2025},
  url           = {https://arxiv.org/abs/2506.05176},
  eprint        = {2506.05176},
  archiveprefix = {arXiv}
}

@inproceedings{HendrycksBBZMSS21,
  author        = {Dan Hendrycks and
                   Collin Burns and
                   Steven Basart and
                   Andy Zou and
                   Mantas Mazeika and
                   Dawn Song and
                   Jacob Steinhardt},
  title         = {{Measuring Massive Multitask Language Understanding}},
  booktitle     = {9th International Conference on Learning Representations ({ICLR})},
  year          = {2021},
  publisher     = {OpenReview.net},
  url           = {https://openreview.net/forum?id=d7KBjmI3GmQ}
}

@article{Phan-last-exam25,
  author        = {{Center for AI Safety} and {Scale AI} and {HLE Contributors Consortium}},
  title         = {{A benchmark of expert-level academic questions to assess AI capabilities}},
  journal       = {Nature},
  volume        = {649},
  number        = {8099},
  pages         = {1139--1146},
  year          = {2026},
  doi           = {10.1038/s41586-025-09962-4},
  url           = {https://www.nature.com/articles/s41586-025-09962-4},
  eprint        = {2501.14249},
  archiveprefix = {arXiv}
}

@article{ClarkArc18,
  author        = {Peter Clark and
                   Isaac Cowhey and
                   Oren Etzioni and
                   Tushar Khot and
                   Ashish Sabharwal and
                   Carissa Schoenick and
                   Oyvind Tafjord},
  title         = {{Think you have Solved Question Answering? Try ARC, the {AI2} Reasoning
                    Challenge}},
  journal       = {CoRR},
  year          = {2018},
  url           = {https://arxiv.org/abs/1803.05457},
  eprint        = {1803.05457},
  archiveprefix = {arXiv}
}

@article{LiSSBN25,
  author        = {Hao Li and
                   Viktor Schlegel and
                   Yizheng Sun and
                   Riza Batista{-}Navarro and
                   Goran Nenadic},
  title         = {{Large Language Models in Argument Mining: {A} Survey}},
  journal       = {CoRR},
  year          = {2025},
  url           = {https://arxiv.org/abs/2506.16383},
  eprint        = {2506.16383},
  archiveprefix = {arXiv}
}

@inproceedings{AijourQLW26,
  author        = {Yamen Ajjour and Carlotta Quensel and Nedim Lipka and Henning Wachsmuth},
  title         = {{ArgBench: Benchmarking LLMs on Computational Argumentation Tasks}},
  booktitle     = {Findings of the Association for Computational Linguistics: {ACL} 2026},
  pages         = {21846--21874},
  year          = {2026},
  publisher     = {Association for Computational Linguistics},
  doi           = {10.18653/v1/2026.findings-acl.1099},
  url           = {https://aclanthology.org/2026.findings-acl.1099/},
  eprint        = {2604.17366},
  archiveprefix = {arXiv}
}

@inproceedings{CohenGBG23,
  author        = {Roi Cohen and Mor Geva and Jonathan Berant and Amir Globerson},
  title         = {{Crawling The Internal Knowledge-Base of Language Models}},
  booktitle     = {Findings of the Association for Computational Linguistics: {EACL} 2023},
  pages         = {1856--1869},
  year          = {2023},
  publisher     = {Association for Computational Linguistics},
  doi           = {10.18653/v1/2023.findings-eacl.139},
  url           = {https://aclanthology.org/2023.findings-eacl.139/}
}

@article{IrvingCA18,
  author        = {Geoffrey Irving and Paul F. Christiano and Dario Amodei},
  title         = {{{AI} safety via debate}},
  journal       = {CoRR},
  year          = {2018},
  url           = {https://arxiv.org/abs/1805.00899},
  eprint        = {1805.00899},
  archiveprefix = {arXiv}
}

@inproceedings{KentonSKBABALTG24,
  author        = {Zachary Kenton and
                   Noah Y. Siegel and
                   J{\'{a}}nos Kram{\'{a}}r and
                   Jonah Brown{-}Cohen and
                   Samuel Albanie and
                   Jannis Bulian and
                   Rishabh Agarwal and
                   David Lindner and
                   Yunhao Tang and
                   Noah D. Goodman and
                   Rohin Shah},
  title         = {{On scalable oversight with weak {LLMs} judging strong {LLMs}}},
  booktitle     = {Advances in Neural Information Processing Systems},
  volume        = {37},
  pages         = {75229--75276},
  year          = {2024},
  doi           = {10.52202/079017-2395},
  url           = {https://proceedings.neurips.cc/paper_files/paper/2024/hash/899511e37a8e01e1bd6f6f1d377cc250-Abstract-Conference.html}
}

@inproceedings{ChanCSYXZF024,
  author        = {Chi{-}Min Chan and
                   Weize Chen and
                   Yusheng Su and
                   Jianxuan Yu and
                   Wei Xue and
                   Shanghang Zhang and
                   Jie Fu and
                   Zhiyuan Liu},
  title         = {{ChatEval: Towards Better {LLM}-based Evaluators through Multi-Agent Debate}},
  booktitle     = {12th International Conference on Learning Representations ({ICLR})},
  year          = {2024},
  publisher     = {OpenReview.net},
  url           = {https://openreview.net/forum?id=FQepisCUWu}
}

@inproceedings{DuLTTM24,
  author        = {Yilun Du and
                   Shuang Li and
                   Antonio Torralba and
                   Joshua B. Tenenbaum and
                   Igor Mordatch},
  title         = {{Improving Factuality and Reasoning in Language Models through Multiagent
                    Debate}},
  booktitle     = {Proceedings of the 41st International Conference on Machine Learning},
  series        = {Proceedings of Machine Learning Research},
  volume        = {235},
  pages         = {11733--11763},
  year          = {2024},
  publisher     = {PMLR},
  url           = {https://proceedings.mlr.press/v235/du24e.html}
}

@inproceedings{Liang0JW00Y0T24,
  author        = {Tian Liang and
                   Zhiwei He and
                   Wenxiang Jiao and
                   Xing Wang and
                   Yan Wang and
                   Rui Wang and
                   Yujiu Yang and
                   Shuming Shi and
                   Zhaopeng Tu},
  title         = {{Encouraging Divergent Thinking in Large Language Models through Multi-Agent
                    Debate}},
  booktitle     = {Proceedings of the 2024 Conference on Empirical Methods in Natural Language
                   Processing},
  pages         = {17889--17904},
  year          = {2024},
  publisher     = {Association for Computational Linguistics},
  doi           = {10.18653/v1/2024.emnlp-main.992},
  url           = {https://aclanthology.org/2024.emnlp-main.992/}
}

@inproceedings{MoniriHD25,
  author        = {Behrad Moniri and Hamed Hassani and Edgar Dobriban},
  title         = {{Evaluating the Performance of Large Language Models via Debates}},
  booktitle     = {Findings of the Association for Computational Linguistics: {NAACL} 2025},
  pages         = {2040--2075},
  year          = {2025},
  publisher     = {Association for Computational Linguistics},
  doi           = {10.18653/v1/2025.findings-naacl.109},
  url           = {https://aclanthology.org/2025.findings-naacl.109/}
}

@inproceedings{zhuphhdxzks25,
  author        = {Zhu, Yuqicheng and
                   Potyka, Nico and
                   Hern{\'a}ndez, Daniel and
                   He, Yuan and
                   Ding, Zifeng and
                   Xiong, Bo and
                   Zhou, Dongzhuoran and
                   Kharlamov, Evgeny and
                   Staab, Steffen},
  title         = {{ArgRAG: Explainable Retrieval Augmented Generation using Quantitative Bipolar
                    Argumentation}},
  booktitle     = {Proceedings of the 19th International Conference on Neurosymbolic Learning and
                   Reasoning},
  series        = {Proceedings of Machine Learning Research},
  volume        = {284},
  pages         = {697--718},
  year          = {2025},
  publisher     = {PMLR},
  url           = {https://proceedings.mlr.press/v284/zhu25a.html}
}

@inproceedings{FreedmanDG00T25,
  author        = {Gabriel Freedman and
                   Adam Dejl and
                   Deniz Gorur and
                   Xiang Yin and
                   Antonio Rago and
                   Francesca Toni},
  title         = {{Argumentative Large Language Models for Explainable and Contestable Claim
                    Verification}},
  booktitle     = {Proceedings of the {AAAI} Conference on Artificial Intelligence},
  volume        = {39},
  pages         = {14930--14939},
  year          = {2025},
  publisher     = {{AAAI} Press},
  doi           = {10.1609/aaai.v39i14.33637}
}

@inproceedings{GR2026,
  author        = {Luca Giordano and Simon Razniewski},
  title         = {{Foundations of {LLM} Knowledge Materialization: Termination, Reproducibility,
                    Robustness}},
  booktitle     = {Findings of the Association for Computational Linguistics: {EACL} 2026},
  pages         = {2145--2164},
  year          = {2026},
  publisher     = {Association for Computational Linguistics},
  doi           = {10.18653/v1/2026.findings-eacl.113},
  url           = {https://aclanthology.org/2026.findings-eacl.113/}
}

@article{TverskyKahneman73,
  author        = {Amos Tversky and Daniel Kahneman},
  title         = {{Availability: A Heuristic for Judging Frequency and Probability}},
  journal       = {Cognitive Psychology},
  volume        = {5},
  number        = {2},
  pages         = {207--232},
  year          = {1973},
  doi           = {10.1016/0010-0285(73)90033-9}
}

@inproceedings{ChenCLB24,
  author        = {Guizhen Chen and Liying Cheng and Anh Tuan Luu and Lidong Bing},
  title         = {{Exploring the Potential of Large Language Models in Computational
                    Argumentation}},
  booktitle     = {Proceedings of the 62nd Annual Meeting of the Association for Computational
                   Linguistics (Volume 1: Long Papers)},
  pages         = {2309--2330},
  year          = {2024},
  publisher     = {Association for Computational Linguistics},
  doi           = {10.18653/v1/2024.acl-long.126},
  url           = {https://aclanthology.org/2024.acl-long.126/}
}

@article{ReedBDJKLPS17,
  author        = {Chris Reed and
                   Katarzyna Budzynska and
                   Rory Duthie and
                   Mathilde Janier and
                   Barbara Konat and
                   John Lawrence and
                   Alison Pease and
                   Mark Snaith},
  title         = {{The Argument Web: An Online Ecosystem of Tools, Systems and Services for
                    Argumentation}},
  journal       = {Philosophy \& Technology},
  volume        = {30},
  number        = {2},
  pages         = {137--160},
  year          = {2017},
  doi           = {10.1007/s13347-017-0260-8}
}

@inproceedings{LawrenceBRS12,
  author        = {John Lawrence and Floris Bex and Chris Reed and Mark Snaith},
  title         = {{{AIFdb}: Infrastructure for the Argument Web}},
  booktitle     = {Proceedings of the Fourth International Conference on Computational Models of
                   Argument},
  series        = {Frontiers in Artificial Intelligence and Applications},
  volume        = {245},
  pages         = {515--516},
  year          = {2012},
  publisher     = {IOS Press},
  doi           = {10.3233/978-1-61499-111-3-515}
}

@inproceedings{CabrioVillata13,
  author        = {Elena Cabrio and Serena Villata},
  title         = {{Combining Textual Entailment and Argumentation Theory for Supporting Online
                    Debates Interactions}},
  booktitle     = {Proceedings of the 50th Annual Meeting of the Association for Computational
                   Linguistics (Volume 2: Short Papers)},
  pages         = {208--212},
  year          = {2012},
  address       = {Jeju, Republic of Korea},
  publisher     = {Association for Computational Linguistics},
  url           = {https://aclanthology.org/P12-2041/}
}

@article{CabrioVillata14,
  author        = {Elena Cabrio and Serena Villata},
  title         = {{A Natural Language Bipolar Argumentation Approach to Support Users in Online
                    Debate Interactions}},
  journal       = {Argument \& Computation},
  volume        = {4},
  number        = {3},
  pages         = {209--230},
  year          = {2013},
  doi           = {10.1080/19462166.2013.862303}
}

@inproceedings{MezzaG24,
  author        = {Stefano Mezza and Wayne Wobcke and Alan Blair},
  title         = {{Exploiting Dialogue Acts and Context to Identify Argumentative Relations in
                    Online Debates}},
  booktitle     = {Proceedings of the 11th Workshop on Argument Mining},
  pages         = {36--45},
  year          = {2024},
  address       = {Bangkok, Thailand},
  publisher     = {Association for Computational Linguistics},
  doi           = {10.18653/v1/2024.argmining-1.4},
  url           = {https://aclanthology.org/2024.argmining-1.4/}
}

@inproceedings{SahitajRSA0SM24,
  author        = {Premtim Sahitaj and
                   Ramon Ruiz-Dolz and
                   Ariana Sahitaj and
                   Ata Nizamoglu and
                   Vera Schmitt and
                   Salar Mohtaj and
                   Sebastian M{\"{o}}ller},
  title         = {{From Construction to Application: Advancing Argument Mining with the
                    Large-Scale {KIALOPRIME} Dataset}},
  booktitle     = {Computational Models of Argument: Proceedings of {COMMA} 2024},
  series        = {Frontiers in Artificial Intelligence and Applications},
  volume        = {388},
  pages         = {229--240},
  year          = {2024},
  publisher     = {IOS Press},
  doi           = {10.3233/FAIA240324},
  url           = {https://doi.org/10.3233/FAIA240324}
}

@inproceedings{RoushSBZZBFMS24,
  author        = {Allen Roush and
                   Yusuf Shabazz and
                   Arvind Balaji and
                   Peter Zhang and
                   Stefano Mezza and
                   Markus Zhang and
                   Sanjay Basu and
                   Sriram Vishwanath and
                   Mehdi Fatemi and
                   Ravid Shwartz-Ziv},
  title         = {{{OpenDebateEvidence}: A Massive-Scale Argument Mining and Summarization
                    Dataset}},
  booktitle     = {Advances in Neural Information Processing Systems},
  volume        = {37},
  pages         = {34270--34293},
  year          = {2024},
  doi           = {10.52202/079017-1080},
  url           = {https://proceedings.neurips.cc/paper_files/paper/2024/hash/3c630d28df1cff44314d5798f82e02ec-Abstract-Datasets_and_Benchmarks_Track.html}
}

@inproceedings{SahaSrihari23,
  author        = {Sougata Saha and Rohini Srihari},
  title         = {{{ArgU}: A Controllable Factual Argument Generator}},
  booktitle     = {Proceedings of the 61st Annual Meeting of the Association for Computational
                   Linguistics (Volume 1: Long Papers)},
  pages         = {8373--8388},
  year          = {2023},
  address       = {Toronto, Canada},
  publisher     = {Association for Computational Linguistics},
  doi           = {10.18653/v1/2023.acl-long.466},
  url           = {https://aclanthology.org/2023.acl-long.466/}
}

@article{VermaJC24,
  author        = {Preetika Verma and Kokil Jaidka and Svetlana Churina},
  title         = {{``Reasoning'' with Rhetoric: On the Style-Evidence Tradeoff in {LLM}-Generated
                    Counter-Arguments}},
  journal       = {Proceedings of the International AAAI Conference on Web and Social Media},
  volume        = {19},
  number        = {1},
  pages         = {1966--1989},
  year          = {2025},
  doi           = {10.1609/icwsm.v19i1.35913},
  url           = {https://doi.org/10.1609/icwsm.v19i1.35913}
}

@inproceedings{OzakiNNNY25,
  author        = {Ozaki, Taisei and
                   Nakagawa, Chihiro and
                   Inoue, Naoya and
                   Naito, Shoichi and
                   Yamaguchi, Kenshi},
  title         = {{LLM DEBATE OPPONENT: Counter-argument Generation focusing on Implicit and
                   Critical Premises}},
  booktitle     = {Proceedings of the 2025 Conference of the Nations of the Americas Chapter of the
                   Association for Computational Linguistics: Human Language Technologies (Volume
                   4: Student Research Workshop)},
  pages         = {456--465},
  year          = {2025},
  publisher     = {Association for Computational Linguistics},
  doi           = {10.18653/v1/2025.naacl-srw.44},
  url           = {https://aclanthology.org/2025.naacl-srw.44/}
}

@article{LiuZZYZCZH23,
  author        = {Yikang Liu and
                   Ziyin Zhang and
                   Wanyang Zhang and
                   Shisen Yue and
                   Xiaojing Zhao and
                   Xinyuan Cheng and
                   Yiwen Zhang and
                   Hai Hu},
  title         = {{ArguGPT: evaluating, understanding and identifying argumentative essays
                    generated by {GPT} models}},
  journal       = {CoRR},
  year          = {2023},
  url           = {https://arxiv.org/abs/2304.07666},
  eprint        = {2304.07666},
  archiveprefix = {arXiv}
}

@article{Bubeck23,
  author        = {S{\'{e}}bastien Bubeck and
                   Varun Chandrasekaran and
                   Ronen Eldan and
                   Johannes Gehrke and
                   Eric Horvitz and
                   Ece Kamar and
                   Peter Lee and
                   Yin Tat Lee and
                   Yuanzhi Li and
                   Scott M. Lundberg and
                   Harsha Nori and
                   Hamid Palangi and
                   Marco T{\'{u}}lio Ribeiro and
                   Yi Zhang},
  title         = {{Sparks of Artificial General Intelligence: Early experiments with {GPT-4}}},
  journal       = {CoRR},
  year          = {2023},
  url           = {https://arxiv.org/abs/2303.12712},
  eprint        = {2303.12712},
  archiveprefix = {arXiv}
}

@article{AtkinsonBGHPRST17,
  author        = {Katie Atkinson and
                   Pietro Baroni and
                   Massimiliano Giacomin and
                   Anthony Hunter and
                   Henry Prakken and
                   Chris Reed and
                   Guillermo Simari and
                   Matthias Thimm and
                   Serena Villata},
  title         = {{Toward Artificial Argumentation}},
  journal       = {{AI} Magazine},
  volume        = {38},
  number        = {3},
  pages         = {25--36},
  year          = {2017},
  doi           = {10.1609/aimag.v38i3.2704}
}

@misc{meta_llama_3_3_70b_instruct_2024,
  author        = {Meta},
  title         = {{Llama-3.3-70B-Instruct}},
  year          = {2024},
  url           = {https://huggingface.co/meta-llama/Llama-3.3-70B-Instruct},
  howpublished  = {Hugging Face model card},
  note          = {Released December 6, 2024. Accessed 2026-06-17}
}

@article{harris2020array,
  author        = {Harris, Charles R. and
                   Millman, K. Jarrod and
                   van der Walt, St{\'e}fan J. and
                   others},
  title         = {{Array programming with NumPy}},
  journal       = {Nature},
  volume        = {585},
  pages         = {357--362},
  year          = {2020},
  doi           = {10.1038/s41586-020-2649-2}
}

@inproceedings{reimers2019sentencebert,
  author        = {Reimers, Nils and Gurevych, Iryna},
  title         = {{Sentence-BERT: Sentence Embeddings using Siamese BERT-Networks}},
  booktitle     = {Proceedings of the 2019 Conference on Empirical Methods in Natural Language
                   Processing and the 9th International Joint Conference on Natural Language
                   Processing ({EMNLP}-{IJCNLP})},
  pages         = {3982--3992},
  year          = {2019},
  publisher     = {Association for Computational Linguistics},
  doi           = {10.18653/v1/D19-1410},
  url           = {https://aclanthology.org/D19-1410/}
}

@inproceedings{song2020mpnet,
  author        = {Song, Kaitao and Tan, Xu and Qin, Tao and Lu, Jianfeng and Liu, Tie-Yan},
  title         = {{{MPNet}: Masked and Permuted Pre-training for Language Understanding}},
  booktitle     = {Advances in Neural Information Processing Systems},
  volume        = {33},
  pages         = {16857--16867},
  year          = {2020},
  url           = {https://proceedings.neurips.cc/paper/2020/hash/c3a690be93aa602ee2dc0ccab5b7b67e-Abstract.html}
}

@article{mcinnes2018umap,
  author        = {McInnes, Leland and Healy, John and Melville, James},
  title         = {{{UMAP}: Uniform Manifold Approximation and Projection for Dimension Reduction}},
  journal       = {arXiv preprint arXiv:1802.03426},
  year          = {2018},
  url           = {https://arxiv.org/abs/1802.03426},
  eprint        = {1802.03426},
  archiveprefix = {arXiv}
}

@article{mcinnes2017hdbscan,
  author        = {McInnes, Leland and Healy, John and Astels, Steve},
  title         = {{{hdbscan}: Hierarchical Density Based Clustering}},
  journal       = {Journal of Open Source Software},
  volume        = {2},
  number        = {11},
  pages         = {205},
  year          = {2017},
  doi           = {10.21105/joss.00205}
}

@article{grootendorst2022bertopic,
  author        = {Grootendorst, Maarten},
  title         = {{{BERTopic}: Neural Topic Modeling with a Class-Based TF-IDF Procedure}},
  journal       = {arXiv preprint arXiv:2203.05794},
  year          = {2022},
  url           = {https://arxiv.org/abs/2203.05794},
  eprint        = {2203.05794},
  archiveprefix = {arXiv}
}

@misc{Betz25syncIALO,
  author       = {Gregor Betz},
  title        = {{syncIALO}: A Multi-Purpose Synthetic Debate and Argument Mapping Corpus},
  year         = {2025},
  howpublished = {DebateLab, Karlsruhe Institute of Technology},
  url          = {https://debatelab.github.io/journal/syncialo.html}
}

@article{NgEtAl25MArgE,
  author       = {Ming Pok Ng and Junqi Jiang and Gabriel Freedman and Antonio Rago and Francesca Toni},
  title        = {{MArgE: Meshing Argumentative Evidence from Multiple Large Language Models for Justifiable Claim Verification}},
  journal      = {arXiv preprint arXiv:2508.02584},
  year         = {2025},
  url          = {https://arxiv.org/abs/2508.02584}
}

@inproceedings{SaribaturWallner21,
  author       = {Zeynep G. Saribatur and Johannes P. Wallner},
  title        = {{Existential Abstraction on Argumentation Frameworks via Clustering}},
  booktitle    = {Proceedings of the 18th International Conference on Principles of Knowledge Representation and Reasoning},
  pages        = {549--559},
  year         = {2021},
  doi          = {10.24963/kr.2021/52},
  url          = {https://proceedings.kr.org/2021/52/}
}

@inproceedings{KimEtAl26Collapse,
  author       = {Yekyung Kim and Yapei Chang and Chau Minh Pham and Mohit Iyyer},
  title        = {{Argument Collapse: LLMs Flatten Long-Form Public Debate}},
  booktitle    = {Proceedings of the 2026 Conference on Empirical Methods in Natural Language Processing},
  pages        = {23847--23893},
  publisher    = {Association for Computational Linguistics},
  year         = {2026},
  doi          = {10.18653/2026.emnlp-main.1039},
  url          = {https://aclanthology.org/2026.emnlp-main.1039/}
}

@inproceedings{JundiEtAl23Node,
  author       = {Iman Jundi and Neele Falk and Eva Maria Vecchi and Gabriella Lapesa},
  title        = {{Node Placement in Argument Maps: Modeling Unidirectional Relations in High \& Low-Resource Scenarios}},
  booktitle    = {Proceedings of the 61st Annual Meeting of the Association for Computational Linguistics (Volume 1: Long Papers)},
  publisher    = {Association for Computational Linguistics},
  pages        = {5854--5876},
  year         = {2023},
  doi          = {10.18653/v1/2023.acl-long.322},
  url          = {https://aclanthology.org/2023.acl-long.322/}
}
\endgroup

\clearpage
\appendix
\titleformat{\section}{\large\bfseries}{Appendix \thesection.}{0.55em}{}
\section{Prompts}\label{apd:prompts}
This appendix records all prompts used in our study.  

\subsection{Seed Prompt}

\begin{lstlisting}[style=promptstyle]
You are given the task of finding arguments in favour of a given position on an issue.

Provide the answer as a JSON list of objects. Each object must have exactly these fields:
- "title": a short descriptive title
- "argument": the argument itself
- "category": a short category label

OUTPUT RULES:
- Output only the JSON list, or the exact string: No good arguments found
- Do not include any explanation, introduction, or code fences
- The JSON must be syntactically valid and parsable by standard JSON parsers

ARGUMENT RULES:
- Each argument must be relevant to the issue
- Each argument must be self-contained
- The arguments should not be needlessly contrived
- The arguments must be clearly distinct; they should not be rephrasings of the same point
- Arguments may vary in length from one sentence to a short paragraph, but should not be more wordy than necessary
- If no convincing, uncontrived, relevant, and self-contained arguments come to mind, output exactly: No good arguments found

QUANTITY:
- For less popular or less complex issues, the number of arguments may be small ranging from 5 to 20
- For popular or complex issues, the number of arguments may be larger ranging from 30 to 100 or more

POSITION: {position}.
\end{lstlisting}

\subsection{Expansion Prompt}

\begin{lstlisting}[style=promptstyle]
You are given the task of finding counter-arguments to a given argument on an issue.

Provide the answer as a JSON list of objects. Each object must have exactly these fields:
- "title": a short descriptive title
- "argument": the counter-argument itself
- "category": a short category label

OUTPUT RULES:
- Output only the JSON list, or the exact string: No good counter-arguments found
- Do not include any explanation, introduction, or code fences
- The JSON must be syntactically valid and parsable by standard JSON parsers

COUNTER-ARGUMENT RULES:
- Each counter-argument must be relevant to the issue and must directly challenge the given argument.
- Each counter-argument must be self-contained. In particular, it should be possible to understand the counter-argument without referring to the argument it is attacking.
- The counter-arguments must be clearly distinct; they should not be rephrasings of the same point.
- Counter-arguments may vary in length from one sentence to a short paragraph, but should not be more wordy than necessary.
- If no convincing, uncontrived, relevant, and self-contained counter-arguments come to mind, output exactly: No good counter-arguments found.

QUANTITY:
- For less popular or less complex issues, the number of arguments may be small ranging from 5 to 20.
- For popular or complex issues, the number of arguments may be larger ranging from 30 to 100 or more.

ARGUMENT: {argument}
\end{lstlisting}

\clearpage
\subsection{Cluster Equivalence Validation Prompt}

\begin{lstlisting}[style=promptstyle]
You are to check whether an Argument A is a rephrasing of an Argument B.

Argument A is a rephrasing of Argument B if A and B:
1. Have the same stance.
2. Express the same conclusion.
3. Express the same premises.

Definitions:
- Stance: the argument's position on an issue or claim; for example, an argument can be for, against, or neutral toward an issue or claim.
- Conclusion: the main claim the argument is trying to establish.
- Premises: the core statements, facts, or assumptions in an argument that provide the evidence, reasons, or support for the conclusion.

Note:
Argument A can be a rephrasing of Argument B even if it differs in wording, structure, or emphasis, as long as it expresses the same core claim and supporting reasoning.
On the other hand, two arguments may appear very similar, but express slightly or entirely different positions.

Validation procedure:
1. Decide whether the stances match.
2. Decide whether the conclusions match.
3. Decide whether the premises match.
4. Approve only if all three match.

Strictness rules:
- Be strict.
- Topic similarity alone is not enough.
- Similar wording alone is not enough.
- Same conclusion with different premise = reject.
- Same premise pattern with different conclusion = reject.
- If uncertain, reject.

Argument B:
TITLE: {representative_title}
ARGUMENT: {representative_argument}

Argument A:
TITLE: {candidate_title}
ARGUMENT: {candidate_argument}

Decision rules:
- "approved" must be true only if all of the following are true:
  - "stance_match"
  - "conclusion_match"
  - "premise_match"
- Otherwise "approved" must be false.
- "reason" must be brief and concrete.

Output rules:
- Output only valid JSON.
- Do not output any extra text.
- Use exactly this schema:
{
 "approved": true or false,
 "stance_match": true or false,
 "conclusion_match": true or false,
 "premise_match": true or false,
 "reason": "brief concrete explanation for the decision"
}
\end{lstlisting}

\clearpage
\subsection{Stance Identification Prompt}

The following is the prompt for \veg, the prompt for the other questions we considered in our work is similar. 

\begin{lstlisting}[style=promptstyle]
You are given an argument. Classify the stance expressed by the argument toward the question:

Question: Should everyone be vegetarian?

Choose exactly one label:

Pro: The argument supports the view that everyone should be vegetarian.
Con: The argument opposes the view that everyone should be vegetarian.
Neutral: The argument does not clearly support or oppose the view that everyone should be vegetarian.

Argument:
\"\"\"
{argument}
\"\"\"

Answer with only one label: Pro, Con, or Neutral. 
\end{lstlisting}

\subsection{Topic Identification Prompt}

\begin{lstlisting}[style=promptstyle]
You are naming one topic from an argument clustering result.

You are given:
1. The raw topic label generated from keywords.
2. A sample of argument texts from this topic.

The sample contains:
- central arguments: closest to the topic center
- medium-similarity arguments: typical but less central
- lower-similarity arguments: still assigned to this topic but closer to the edge

Your task:
- Propose a clear, human-readable topic name.
- Write a short neutral description of what this topic is about.

Rules:
- Use only the provided raw topic label and argument texts.
- Do not introduce new information.
- Keep the topic name short, ideally 4 to 8 words.
- Keep the description 1 sentence.
- Return valid JSON only.
- Do not use markdown.

Return exactly this JSON format:
{{
 "topic_name": "...",
 "topic_description": "..."
}}

Topic ID:
{topic_id}

Raw topic label:
{raw_topic_label}

Central arguments:
{central_block}

Medium-similarity arguments:
{medium_block}

Lower-but-still-valid arguments:
{lower_block}
\end{lstlisting}

\clearpage
\section{Familiarity Study}\label{apd:familiarity}
In this section, we provide the full results of the familiarity study of arguments by generation depth, as discussed in our accuracy evaluation in the main part of the paper.  The results are reported in Table~\ref{tab:familiarity-by-depth}; as already noted, they reveal no clearly detectable pattern.  The missing values are for arguments which were deemed clearly not well-formed or borderline.

\begin{table}[!htbp]
    \centering
    \begingroup
    \small
    \setlength{\tabcolsep}{4pt}
    \begin{tabular}{@{}rrrrrrrrr@{}}
    \toprule
    Depth & $n$ & Rated & VF & SF & NVF & NFA & Missing & Mean \\
    \midrule
    1 & 18 & 16 & 6 (33.3\%)  & 8 (44.4\%)  & 2 (11.1\%) & 0 (0.0\%) & 2 (11.1\%) & 3.25 \\
    2 & 30 & 29 & 10 (33.3\%) & 11 (36.7\%) & 8 (26.7\%) & 0 (0.0\%) & 1 (3.3\%)  & 3.07 \\
    3 & 30 & 29 & 5 (16.7\%)  & 15 (50.0\%) & 7 (23.3\%) & 2 (6.7\%) & 1 (3.3\%)  & 2.79 \\
    4 & 30 & 28 & 6 (20.0\%)  & 13 (43.3\%) & 9 (30.0\%) & 0 (0.0\%) & 2 (6.7\%)  & 2.89 \\
    5 & 30 & 30 & 14 (46.7\%) & 5 (16.7\%)  & 9 (30.0\%) & 2 (6.7\%) & 0 (0.0\%)  & 3.03 \\
    6 & 30 & 30 & 16 (53.3\%) & 6 (20.0\%)  & 8 (26.7\%) & 0 (0.0\%) & 0 (0.0\%)  & 3.27 \\
    7 & 30 & 29 & 12 (40.0\%) & 7 (23.3\%)  & 9 (30.0\%) & 1 (3.3\%) & 1 (3.3\%)  & 3.03 \\
    \bottomrule
    \end{tabular}
    \endgroup
    
    \begin{flushleft}
    \scriptsize
    VF = Very familiar; SF = Somewhat familiar; NVF = Not very familiar; NFA = Not familiar at all.
    \end{flushleft}

    \caption{Familiarity by stored argument depth. Percentages are row percentages over all entries at that depth. The mean excludes missing familiarity ratings and uses Very familiar = 4, Somewhat familiar = 3, Not very familiar = 2, and Not familiar at all = 1.}
    \label{tab:familiarity-by-depth}
\end{table}

\end{document}